\documentclass[conference]{IEEEtran}
\IEEEoverridecommandlockouts
\usepackage[T1]{fontenc}
\usepackage{mathptmx}
\usepackage{amsmath,amssymb,amsfonts}
\usepackage{amsthm}

\usepackage{graphicx}
\usepackage{cite}
\usepackage{booktabs}
\usepackage{multirow}
\usepackage{xcolor}
\usepackage{url}
\usepackage[utf8]{inputenc}
\usepackage{lettrine}
\usepackage{algorithm}
\usepackage{algorithmic}
\usepackage{caption}
\begin{document}
\setlength{\columnsep}{0.21in}
\addtolength{\topmargin}{5pt}

\title{Curvature-Aware Federated Edge Fine-Tuning: An Adaptive Sparse Framework with Fisher Information for Wireless Embodied Agents}

\author{
\IEEEauthorblockN{Lin Li\textsuperscript{1},
Lixin Li\textsuperscript{1,2},
Wensheng Lin\textsuperscript{1,2},
Yufeng Zheng\textsuperscript{1},
and Zhu Han\textsuperscript{3}}
\IEEEauthorblockA{\textsuperscript{1}School of Electronics and Information,
Northwestern Polytechnical University, Xi'an, China}
\IEEEauthorblockA{\textsuperscript{2}DecoreX Intelligent Technologies Co., Ltd., Xi'an 710075 China.}
\IEEEauthorblockA{\textsuperscript{3}Department of Electrical and Computer Engineering,
University of Houston, Houston, TX, USA}
\thanks{This paper has been accepted for publication in IEEE GLOBECOM 2026.}
\thanks{Corresponding authors: Lixin Li, Wensheng Lin.
This work was supported in part by National Natural Science Foundation of China under Grants 62571450 and 62101450, in part by Key Research and Development Program of Shaanxi under Grants 2025CY-YBXM-043 and 2025CG-GJHX-15, in part by Shanghai Academy of Spaceflight Technology under Grant SAST2025-037, in part by the Open Fund of Intelligent Control Laboratory, in part by the Fundamental Research Funds of Shaanxi Key Laboratory of Meta-Synthesis for Electronic and Information System under Grant SX-EILAB-202604, in part by NSF CNS-2107216, CNS-2128368, CMMI-2222810, ECCS-2302469, US Department of Transportation, Toyota and Amazon.\vspace{-11.7pt}}
}

\maketitle

\begin{abstract}
Deploying large foundation models in embodied federated edge networks faces a 
dual bottleneck: the uplink volume of parameter-efficient fine-tuning exceeds 
the capacity of bandwidth-constrained wireless links; conventional magnitude-based 
compression ignores loss curvature and erroneously discards action-critical 
parameters, causing embodied task failures; and time-varying fading channels render 
static compression budgets either wasteful or deadline-violating. To address this, 
we propose CAFE (Curvature-Aware Federated Edge Fine-Tuning), a sparse uplink 
framework built on two complementary mechanisms. On the compression side, a 
Fisher-information-based selection rule scores each LoRA (Low-Rank Adaptation) update by curvature-weighted 
information density, preventing the convergence collapse caused by magnitude-based 
compression in embodied multi-agent federated learning. On the transmission side, 
a 3GPP-compliant channel-adaptive protocol dynamically translates instantaneous 
uplink capacity into a per-round compression budget $K(t)$ under hard latency constraints. 
Evaluations on a 40-client federated network running OpenVLA across three representative
 wireless regimes show that CAFE reduces communication overhead while improving accuracy 
 by 8.9 percentage points over the full-communication baseline, achieving over 91\% of the 
 centralized performance ceiling and validating the joint effectiveness of curvature-aware 
 selection and channel-adaptive budget allocation across diverse channel conditions.
\end{abstract}


\section{Introduction}
\label{sec:intro}

The convergence of embodied intelligence and sixth-generation (6G) wireless networks~\cite{liang2026adaptive}  
is reshaping the frontier of edge computing. Autonomous agents---robots, unmanned 
aerial vehicles~\cite{zheng2026optimal}, and intelligent vehicles---must close a continuous perception--reasoning--action 
loop over heterogeneous sensorimotor streams in real time, demanding the expressive 
power of large foundation models that were historically confined to centralized data 
centers~\cite{letaief2022edge}. Deploying and continuously adapting such models directly 
at the wireless edge, where latency budgets are tight and raw task data cannot leave the 
device, has therefore become a key challenge for next-generation intelligent systems~\cite{zhang2025semantic}. 
Federated Learning (FL)~\cite{mcmahan2017communication} offers a principled mechanism 
for this setting: distributed edge clients collaboratively adapt a shared foundation 
model through local training and gradient aggregation, with raw task data remaining 
on-device.

Yet this paradigm faces a dual bottleneck rooted in wireless physics. Even with 
Parameter-Efficient Fine-Tuning (PEFT) via Low-Rank Adaptation (LoRA)~\cite{hu2022lora}, 
the residual uplink volume per round exceeds the capacity of bandwidth-constrained edge 
links~\cite{3gpp38901}, causing latencies that violate the deadlines of embodied 
applications~\cite{kim2024openvla}. Compounding this, conventional magnitude-based 
compression~\cite{lin2017deep} ignores loss-landscape curvature and erroneously discards 
action-critical parameters---those that directly govern physical task outcomes yet 
accumulate small gradient magnitudes during LoRA fine-tuning due to strong pretrained 
priors---causing embodied task failures under aggressive compression. Meanwhile, 
time-varying uplink capacity $B_i(t)$ renders static compression budgets infeasible: 
sized for average throughput they violate latency deadlines under deep fades; 
sized for worst-case they waste bandwidth otherwise.

Existing methods address these challenges only partially. FedProx~\cite{li2020federated}, 
SCAFFOLD~\cite{karimireddy2020scaffold}, and FedNova~\cite{wang2020tackling} mitigate 
client heterogeneity but do not address compression. Gradient compression 
methods~\cite{lin2017deep,reisizadeh2020fedpaq} ignore loss-landscape curvature and 
channel dynamics. FedVLA~\cite{miao2025fedvla} and HetLoRA~\cite{cho2024heterogeneous} 
target heterogeneous aggregation but assume adequate uplink capacity. No existing work 
jointly addresses curvature-aware compression and channel-adaptive budgeting for federated 
foundation-model fine-tuning in embodied settings.

To overcome the dual bottleneck of curvature-blind compression and
channel-inflexible budgeting, we design CAFE(Curvature-Aware
Federated Edge Fine-Tuning) as an end-to-end sparse
uplink framework that jointly addresses compression quality and channel
adaptivity. The main contributions are as follows.

\begin{itemize}
\item To address the convergence collapse caused by magnitude-based compression in 
embodied multi-agent federated learning, we introduce a Fisher-information-based 
curvature-weighted scoring method that elevates parameter selection from naive 
magnitude ranking to strict second-order loss optimality, and prove that this 
strategy significantly widens the robust sparsification boundary.

\item To resolve the transmission timeout in embodied FL caused by the mismatch 
between dynamic channel fluctuations and rigid compression rates, we design a 
channel-adaptive transmission protocol based on Fisher-driven sparsification 
and heterogeneity-compatible aggregation, which dynamically translates 
instantaneous uplink capacity into a per-round compression budget $K(t)$, 
guaranteeing deadline compliance across all fading conditions.

\item Simulations on a federated network based on the OpenVLA foundation model 
across three 3GPP-compliant channel regimes demonstrate that CAFE reduces 
communication overhead while surpassing full-communication baselines in accuracy, 
confirming the joint effectiveness of curvature-aware selection and 
channel-adaptive budget allocation across diverse channel conditions.
\end{itemize}
\section{System Model and Problem Formulation}

\subsection{Network and Adaptation Model}

We consider a federated edge network of $N$ heterogeneous embodied
agents (clients)---robots, unmanned aerial vehicles, and intelligent
vehicles---each holding a private local dataset $\mathcal{D}_i$ of
$n_i$ samples ($n = \sum_i n_i$). Clients collaboratively fine-tune a
shared foundation model without transmitting raw data. We adopt
LoRA~\cite{hu2022lora} for parameter-efficient adaptation: for a
pre-trained weight $W_0$, the update is parameterized as
$\mathbf{W} = W_0 + \frac{\alpha}{r}BA$, where $B \in \mathbb{R}^{d
\times r}$ and $A \in \mathbb{R}^{r \times k}$ are low-rank trainable
matrices and $W_0$ remains frozen. Despite reducing trainable parameters
to tens of millions, a single LoRA update for a 7B-parameter model
(e.g., OpenVLA-7B~\cite{kim2024openvla}) still far exceed the per-round uplink
budgets of bandwidth-constrained edge links.
Compounding this bottleneck, clients executing semantically diverse
tasks produce heterogeneous gradient updates that can interfere
destructively under naive aggregation; this is addressed via PSO
compatibility in Section.~\ref{sec:pso_compat}.

\subsection{Wireless Uplink Channel Model}
\label{sec:channel}

To quantify the per-round budget $K(t)$ driving CAFE's adaptive
compression, we model the uplink as a block-fading channel following
3GPP TR 38.901 UMi guidelines~\cite{3gpp38901}. The
instantaneous receive SNR of client $i$ at round $t$ is:
\begin{equation}
\gamma_i(t) = \frac{P_{tx}\,|h_i(t)|^2}{\sigma^2 \cdot
10^{PL_i^{\text{eff}}(d_i)/10}},
\label{eq:snr}
\end{equation}
where $P_{tx} = 23$\,dBm, $\sigma^2$ is the AWGN noise power, and
$h_i(t) \sim \mathcal{CN}(0,1)$ captures small-scale Rayleigh fading
(or Rician with $K$-factor $\kappa_R$ for LOS
links). The large-scale path loss with
log-normal shadowing follows:
\begin{equation}
PL_i^{\text{eff}}(d_i) = 22.7\log_{10}d_i + 41.0 +
20\log_{10}f_c + X_i,
\label{eq:pathloss}
\end{equation}
where $f_c = 3.5$\,GHz and $X_i \sim \mathcal{N}(0,\sigma_{SF}^2)$.
Under Shannon--Hartley capacity, the
per-round transmission budget under hard latency deadline $\tau$ is:
\begin{equation}
B_i(t) = W_i\log_2\!\bigl(1+\gamma_i(t)\bigr),\quad
K_i(t) = \!\left\lfloor\frac{B_i(t)\cdot\tau}{b}\right\rfloor,
\label{eq:budget}
\end{equation}
where $W_i = W_{total}/N_{active}$ is the OFDMA-allocated bandwidth
and $b = 32$\,bits is the parameter precision. Together, $B_i(t)$ and
$\tau$ translate instantaneous channel quality into a concrete
parameter-count budget, directly linking wireless physics to the
compression subproblem in Section.~\ref{sec:formulation}.

To span the realistic deployment envelope of embodied edge intelligence,
we define three channel regimes by configuring
$\{d_i, \sigma_{SF}, W_i\}$ as in Table~\ref{tab:channel}:
\textbf{(a)}~\emph{Cellular Cell-Edge}---far-range NLOS links with
limited bandwidth, characteristic of dense urban deployments;
\textbf{(b)}~\emph{WiFi-6 Edge}---near-range LOS links with moderate
bandwidth, representative of industrial or indoor scenarios;
\textbf{(c)}~\emph{Mobile Edge}---time-varying Rayleigh fading with
30\,km/h Doppler spread, capturing vehicular and mobile-robot
deployments. The resulting mean throughputs are consistent with measured
edge characteristics~\cite{nishio2019client}, and the three regimes
collectively stress-test CAFE under both static-budget and
dynamically varying channel conditions.

\begin{table}[t]
\caption{3GPP-Compliant Channel Regime Configurations}
\label{tab:channel}
\centering
\small
\setlength{\tabcolsep}{3pt}
\begin{tabular}{l c c c c}
\toprule
Regime & \textbf{$d_i$} & Fading
  & \textbf{$\sigma_{SF}$} & \textbf{$\bar{B}_i$} \\
\midrule
Cell-Edge   & [200,\,300] & Rayleigh         & 7.82 & ${\approx}5$  \\
WiFi-6 Edge & [10,\;50]   & Rician$^\dagger$ & 4.0  & ${\approx}20$ \\
Mobile Edge & varying     & Rayleigh+Doppler & 6.0  & 5--40         \\
\bottomrule
\multicolumn{5}{l}{\footnotesize
  $d_i$: m;\; $\sigma_{SF}$: dB;\; $\bar{B}_i$: Mbps.\;
  $^\dagger\kappa_R = 10$\,dB (LOS).}
\end{tabular}
\end{table}

\subsection{Problem Formulation}
\label{sec:formulation}

The global objective minimizes the weighted empirical risk subject to
the channel-determined per-round uplink constraint:
\begin{equation}
\min_{\theta}\;\mathcal{F}(\theta) := \sum_{i=1}^{N}
p_i\mathcal{L}_i(\theta;\mathcal{D}_i),
\quad\text{s.t.}\;\;|\theta_{\text{upload}}^{(t)}| \le K(t),
\label{eq:obj}
\end{equation}
where $p_i = n_i/n$ and $K(t) = \min_i K_i(t)$ ensures every client
completes its uplink within the common deadline $\tau$. Under this hard
rate constraint, the core question is which $K(t)$ parameters to
transmit so as to minimize convergence degradation. A second-order
loss approximation (derived in Section.~\ref{sec:fisher}) shows that
omitting parameter $j$ incurs expected loss increase proportional to
$\hat{F}_{jj}^{(i)}\cdot(g_j^{(i)})^2$, reducing the per-round
compression to:
\begin{equation}
\max_{\mathcal{S}(t)}\;\sum_{j\in\mathcal{S}(t)}\hat{F}_{jj}^{(i)}
\!\cdot\!\bigl(g_j^{(i)}\bigr)^{\!2}
\quad\text{s.t.}\;\;|\mathcal{S}(t)|\le K(t),
\label{eq:subproblem}
\end{equation}
which directly instantiates a rate--distortion problem: channel
conditions set the rate $K(t)$, and the Fisher-weighted quadratic
loss provides the distortion measure. The closed-form
solution---Top-$K(t)$ selection under curvature-weighted scores---forms
the basis of the CAFE selection rule in Section.~\ref{sec:fisher}.

\section{Proposed CAFE Framework}
\label{sec:method}

\begin{figure*}[t]
    \centering
    \includegraphics[width=0.88\textwidth]{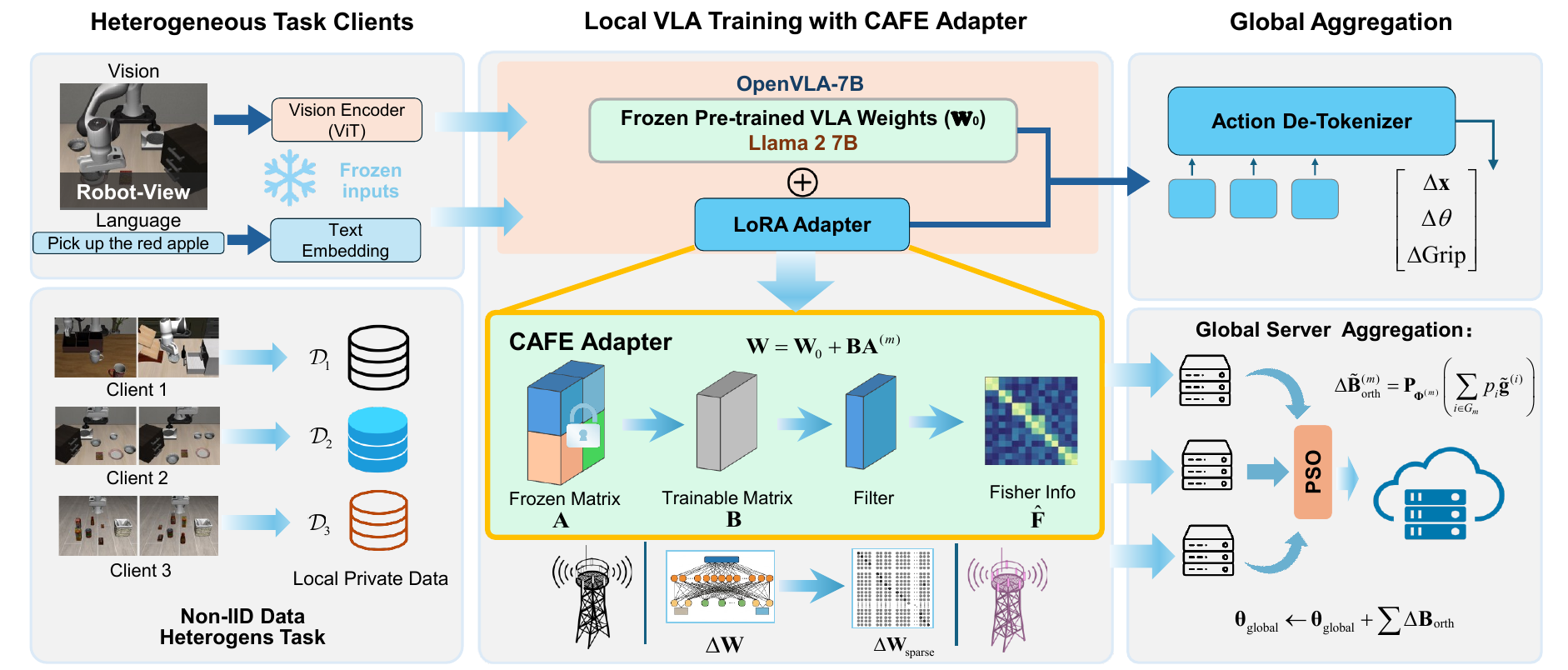}
    \caption{System architecture of CAFE.}
    \label{fig:framework}
\end{figure*}

\subsection{Curvature-Aware Parameter Selection}
\label{sec:fisher}

\subsubsection{Why Magnitude-Based Pruning Fails on Foundation Models}
\label{sec:fisher_motivation}
Top-$K$ magnitude pruning selects parameters with the largest $|g_j^{(i)}|$, implicitly
assuming that update magnitude correlates with parameter importance. This assumption fails
systematically in large foundation models fine-tuned via LoRA. Formally, the interference
induced by transmitting task-$m$ gradients into task-$k$'s loss landscape decomposes as
\begin{equation}
  \mathcal{T}_{m \to k}(\theta)
  \;=\;
  \underbrace{{\nabla F_m}^{\!\top} \nabla F_k}_{\text{first-order: gradient direction}}
  +\;
  \underbrace{\tfrac{1}{2}{\nabla F_m}^{\!\top} H_k \,\nabla F_m}_{\text{second-order: loss curvature}},
  \label{eq:taylor_coupling}
\end{equation}
where $H_k$ is the Hessian of task $k$'s loss. The second-order term is strictly
non-negative regardless of gradient direction and dominates actual loss interference in
the sharp loss geometries of foundation-model output layers. Magnitude pruning is
\emph{blind} to this curvature term: it over-transmits visually rich encoder parameters
whose loss geometry is flat (small $H_k$, large $|\nabla F_m|$) while systematically
discarding output-prediction parameters that reside in high-curvature regions (large $H_k$)
yet accumulate small gradient magnitudes during fine-tuning. Fisher scoring directly
addresses this second-order term, providing a curvature-grounded selection criterion
beyond mere update magnitude---as quantified below.

\subsubsection{Fisher Information as Curvature-Weighted Information Density}
\label{sec:fisher_score}
We quantify per-parameter importance via the second-order loss approximation implied by
Eq.~\eqref{eq:taylor_coupling}. Omitting parameter update $\delta\theta_j$ from
transmission incurs an expected loss increase of
$\approx\frac{1}{2}\hat{F}_{jj}^{(i)}\cdot\delta\theta_j^2$, where
\begin{equation}
  \hat{F}_{jj}^{(i)} = \mathbb{E}\!\left[{\bigl(\nabla\mathcal{L}_i\bigr)_j^2}\right]
  \label{eq:fisher_diag}
\end{equation}
is the diagonal empirical Fisher---a tractable Hessian proxy computable in
$\mathcal{O}(d_{\mathrm{LoRA}})$ without matrix inversion. We define the
curvature-weighted information density score:
\begin{equation}
  s_j = \tfrac{1}{2}\,\hat{F}_{jj}^{(i)}\cdot\bigl(g_j^{(i)}\bigr)^{\!2},
  \label{eq:fisher_score}
\end{equation}
measuring the expected loss penalty if parameter $j$ is omitted from the uplink.
A high score $s_j$ jointly signals a high-curvature region (large $\hat{F}_{jj}$)
undergoing a meaningful update (large $g_j^2$)---precisely the parameters that
maximize information gain per transmitted bit.

\textbf{Rate--distortion interpretation.}
Selecting $\mathcal{S}(t)=\mathrm{Top}$-$K(t)\{s_j\}$ directly solves the compression
subproblem in Eq.~\eqref{eq:subproblem}, minimizing total distortion
$\sum_{j\notin\mathcal{S}(t)}\hat{F}_{jj}^{(i)}\cdot(g_j^{(i)})^2$ under the
channel-imposed rate limit. The analogy to water-filling in multi-carrier
communication is precise: just as water-filling allocates
power to subcarriers with higher SNR, Fisher selection allocates transmission budget to
parameters with higher curvature to minimize training distortion. As $K(t)\to d$
(lossless channel), all parameters are retained; as $K(t)\to 0$ (deep fading), only
the most curvature-critical parameters survive, yielding graceful degradation rather
than catastrophic collapse.

\subsubsection{Dynamic Top-$K$ Sparsification under Time-Varying $K(t)$}
\label{sec:topk}
At each round $t$, client $i$ generates a binary mask retaining the Top-$K(t)$
curvature-weighted parameters:
\begin{equation}
  \tilde{\mathbf{g}}^{(i)} = \mathbf{g}^{(i)} \odot \mathbf{m}_{fisher}^{(i)},
  \label{eq:sparse}
\end{equation}
where $\mathbf{m}_{fisher}^{(i)}\in\{0,1\}^d$ selects the $K(t)$ entries with the highest
$s_j$. The system-wide budget $K(t)=\min_i K_i(t)$ adapts dynamically to instantaneous
channel conditions via Eq.~\eqref{eq:budget}, ensuring all clients satisfy the latency
constraint $\tau$ regardless of individual fading realizations. Diagonal Fisher estimation
requires $\mathcal{O}(d_{\mathrm{LoRA}})$ per round, adding negligible overhead relative
to gradient computation and the $17\times$ uplink reduction it enables.

\subsection{Channel-Adaptive Framework Integration}
\label{sec:adaptive}

\begin{algorithm}[t]
\caption{CAFE: Curvature-Aware Federated Edge Fine-Tuning}
\label{alg:cafe}
\begin{algorithmic}[1]
\REQUIRE LoRA-parameterized model $\theta_0$; channel parameters
         $\{d_i,\sigma_{SF},W_i\}$; latency budget $\tau$;
         rounds $T$; task groups $\{\mathcal{G}_m\}_{m=1}^{M}$
\ENSURE  Fine-tuned parameters $\theta^*$

\STATE Server runs 5 full-gradient warm-up rounds; computes
       $\{\boldsymbol{\Phi}^{(m)}\}_{m=1}^{M}$ via eigendecomposition
       of per-group gradient covariance.

\FOR{round $t = 1$ \TO $T$}

  \FORALL{client $i$ \textbf{in parallel}}
    \STATE Compute local gradient $\mathbf{g}^{(i)}$ on $\mathcal{D}_i$.
    \STATE Estimate diagonal Fisher:
           $\hat{F}_{jj}^{(i)} \leftarrow \mathbb{E}[(\nabla\mathcal{L}_i)_j^2]$.
    \STATE Score each parameter:
           $s_j \leftarrow \tfrac{1}{2}\hat{F}_{jj}^{(i)}\cdot(g_j^{(i)})^2$.
    \STATE Query channel: compute $\gamma_i(t)$ via Eq.~\eqref{eq:snr};
           derive $K_i(t)$ via Eq.~\eqref{eq:budget}.
    \STATE Sparsify: $\tilde{\mathbf{g}}^{(i)} \leftarrow
           \mathbf{g}^{(i)}\odot\mathbf{m}^{(i)}$,
           where $\mathbf{m}^{(i)} = \mathrm{Top}$-$K_i(t)\{s_j\}$.
    \STATE Upload $\tilde{\mathbf{g}}^{(i)}$ to server.
  \ENDFOR

  \STATE $K(t) \leftarrow \min_i K_i(t)$.
  \FORALL{task group $m = 1$ \TO $M$}
    \STATE $\bar{\mathbf{g}}^{(m)} \leftarrow
           \sum_{i\in\mathcal{G}_m}p_i\,\tilde{\mathbf{g}}^{(i)}$
    \STATE $\mathbf{g}_{final}^{(m)} \leftarrow
           \mathcal{P}_{\Phi^{(m)}}\!\bigl(\bar{\mathbf{g}}^{(m)}\bigr)$
  \ENDFOR
  \STATE $\theta_t \leftarrow \theta_{t-1}
         - \eta\textstyle\sum_{m=1}^{M}\mathbf{g}_{final}^{(m)}$.
  \STATE Broadcast $\theta_t$ to all clients.
\ENDFOR
\RETURN $\theta_T$
\end{algorithmic}
\end{algorithm}

CAFE integrates Fisher-driven sparsification with the channel model
(Eqs.~\eqref{eq:snr}--\eqref{eq:budget}) in a two-phase protocol.
Phase~I (warm-up, 5 rounds): All clients upload full gradients
(720\,MB total, amortized over $T$ rounds) to initialize the group aggregation structure
on the server.
Phase~II (sparse fine-tuning, $T$ rounds): At each round, client $i$ queries
the channel model to determine its instantaneous budget $K_i(t)$, computes Fisher scores
$\{s_j\}$ via Eq.~\eqref{eq:fisher_score}, and uploads only the sparse gradient
$\tilde{\mathbf{g}}^{(i)}$ (Eq.~\eqref{eq:sparse}). After group-wise aggregation and
orthogonal projection (Section.~\ref{sec:pso_compat}), the global model updates as:
\begin{equation}
  \theta_t \leftarrow \theta_{t-1} - \eta\sum_{m=1}^{M}\mathbf{g}_{final}^{(m)}.
  \label{eq:update}
\end{equation}
The adaptive $K(t)$ mechanism translates channel quality directly into compression depth:
under the Cell-Edge regime (${\sim}5$\,Mbps) the system operates at ${\sim}5\%$ sparsity
(8.5\,MB/round); under the WiFi-6 regime (${\sim}20$\,Mbps) it expands to
${\sim}24\%$ (34\,MB/round), always utilizing available uplink bandwidth optimally while
respecting the hard deadline $\tau$.

\subsection{Compatibility with Orthogonal Aggregation}
\label{sec:pso_compat}
 
Semantically diverse tasks induce conflicting gradients that amplify cross-group
interference under compression~\cite{farajtabar2020orthogonal,yu2020gradient}.
CAFE resolves this via Principal Subspace Orthogonalization (PSO):
during Phase~I warm-up, the top-$r$ eigenvectors of each group's gradient
covariance $\mathbf{G}^{(m)}(\mathbf{G}^{(m)})^\top$ seed an initial basis
$\mathbf{U}_r^{(m)}$, which is then projected onto the null space of all
preceding group kernels:
\begin{equation}
\boldsymbol{\Phi}^{(m)} = \mathrm{orth}\!\bigl(
(\mathbf{I} - \mathbf{E}^{(m-1)}(\mathbf{E}^{(m-1)})^\top)\,
\mathbf{U}_r^{(m)}\bigr),
\label{eq:pso}
\end{equation}
where $\mathbf{E}^{(m-1)}$ accumulates preceding orthonormal bases, guaranteeing
$\langle\boldsymbol{\Phi}^{(m)},\boldsymbol{\Phi}^{(k)}\rangle=0$, $m\neq k$.
 
Since $\mathcal{P}(\mathbf{g}{\odot}\mathbf{m})\neq\mathcal{P}(\mathbf{g}){\odot}\mathbf{m}$,
projection must follow sparse aggregation (\emph{sparse-first-then-project}),
or the mask reactivates nullified conflict components:
\begin{equation}
\mathbf{g}_{final}^{(m)} = \mathcal{P}_{\Phi^{(m)}}\!\!\left(
  \sum_{i\in\mathcal{G}_m} p_i\,\tilde{\mathbf{g}}^{(i)}\right),
\label{eq:final_agg}
\end{equation}
ensuring inter-group orthogonality while respecting each client's budget $K(t)$.

\section{Experiments}
\label{sec:experiments}

\subsection{Experimental Setup}

We construct a federated network of $N=40$ edge clients on the LIBERO
benchmark~\cite{liu2024libero}, partitioned into $M=4$ task groups of 10 clients
each executing semantically distinct manipulation tasks. We use OpenVLA-7B~\cite{kim2024openvla}
(LLaMA-2-7B backbone) with LoRA ($r=32$), AdamW optimizer
(lr $= 5\times10^{-4}$, batch 16), $T=500$ communication rounds, and latency
budget $\tau = 60$\,s.

\textbf{Channel instantiation.}
The three regimes from Table~\ref{tab:channel} are instantiated by sampling
$d_i$, $X_i$, and $h_i(t)$ according to the corresponding 3GPP parameters at each
round, yielding instantaneous $\gamma_i(t)$ via Eq.~\eqref{eq:snr} and $K_i(t)$
via Eq.~\eqref{eq:budget}. The Mobile Edge regime is the \emph{primary} experimental
setup; Cell-Edge and WiFi-6 Edge regimes are used for cross-regime validation.

\textbf{Baselines.}
(1)~\emph{Non-federated}: IFT (independent fine-tuning per group) and CJT
(centralized joint training, performance ceiling);
(2)~\emph{Full-comm FL}: FedAvg~\cite{mcmahan2017communication},
SCAFFOLD~\cite{karimireddy2020scaffold}, HetLoRA~\cite{cho2024heterogeneous};
(3)~\emph{Sparse/quantized FL at 5\% budget}: FedPAQ~\cite{reisizadeh2020fedpaq}
(4-bit), FedAvg+TopK(5\%), FedAvg+Fisher(5\%), and Random Pruning (5\%),
which randomly selects $K(t)$ parameters per round without importance scoring
and serves as a lower-bound reference for structured selection methods.

\subsection{Main Results}

\begin{table*}[t]
\caption{Task Success Rate and Communication Efficiency.}
\label{tab:main}
\centering
\small
\setlength{\tabcolsep}{5pt}
\begin{tabular}{l l c c c c c}
\toprule
\textbf{Category} & \textbf{Method} & \textbf{Avg SR (\%)} & \textbf{MB/Rnd} &
\textbf{Wall-Clock/Rnd (s)} & \textbf{Rnd$\to$50\%} & \textbf{SR/MB} \\
\midrule
\multicolumn{7}{l}{\textit{(a) Mobile Edge regime --- primary evaluation}} \\
\midrule
\multirow{2}{*}{\textit{Non-Federated}}
  & CJT (Centralized)        & 63.0 & --    & --    & --  & -- \\
  & IFT (Independent)        & 46.8 & --    & --    & --  & -- \\
\midrule
\multirow{3}{*}{\textit{Full-Comm.\ FL}}
  & FedAvg (Full)            & 44.3 & 144.0 & 265$^\dagger$ & N/A & 0.31 \\
  & SCAFFOLD (Full)          & 48.5 & 144.0 & 270$^\dagger$ & N/A & 0.34 \\
  & HetLoRA (Full)           & 44.6 &  72.0 & 135$^\dagger$ & N/A & 0.62 \\
\midrule
\multirow{5}{*}{\textit{Sparse/Quant.\ FL}}
  & FedPAQ~\cite{reisizadeh2020fedpaq} (4-bit) & 40.1 & 36.0 &  63 & N/A & 1.11 \\
  & FedAvg+TopK (5\%)        & 30.9 &  8.5  &  44 & N/A & 3.64 \\
  & FedAvg+Fisher (5\%)      & 36.4 &  8.5  &  47 & N/A & 4.28 \\
  & CAFE (5\%, fixed)        & 57.4 &  8.5  &  52 &  90 & 6.75 \\
  & \textbf{CAFE (dyn.\ $K(t)$, Ours)}
                             & \textbf{59.2} & \textbf{17.3}$^\ddagger$ &
    \textbf{54} & \textbf{78} & \textbf{3.42} \\
\midrule
\multicolumn{7}{l}{\textit{(b) Cross-regime generalization}} \\
\midrule
\multirow{2}{*}{\textit{Cell-Edge}}
  & FedAvg+TopK (5\%)          & 30.9 &  8.5 & 44 & N/A & 3.64 \\
  & \textbf{CAFE (5\%, fixed)} & \textbf{57.4} & \textbf{8.5} & \textbf{52} & \textbf{90} & \textbf{6.75} \\
\midrule
\multirow{2}{*}{\textit{WiFi-6 Edge}}
  & FedAvg+TopK (5\%)                   & 30.9 &  8.5 & 37 & N/A & 3.64 \\
  & \textbf{CAFE (dyn.\ $K(t)$, Ours)} & \textbf{61.0} & \textbf{34.0}$^\S$ & \textbf{52} & \textbf{68} & \textbf{1.79} \\
\bottomrule
\end{tabular}
\vspace{1pt}
\par\raggedright\footnotesize
$^\dagger$144\,MB at 5\,Mbps $\approx$230\,s, violating $\tau{=}60$\,s.\quad
$^\ddagger$Mean; range 8.5--68.0\,MB/round ($5\%$--$47\%$ sparsity).\quad
$^\S$34\,MB/round (${\sim}24\%$) at $\bar{B}_i\approx20$\,Mbps;
SR\,=\,61.0\% interpolated between 57.4\% and 63.0\%.
\end{table*}

We evaluate CAFE against non-federated, full-communication, and sparse/quantized baselines across the Mobile Edge, Cell-Edge, and WiFi-6 Edge regimes, validating robustness to task heterogeneity and uplink constraints. The results show that curvature-aware selection and channel-adaptive budgeting jointly alleviate the communication bottleneck in edge fine-tuning.

\begin{figure}[t]
    \centering
    \includegraphics[width=\linewidth]{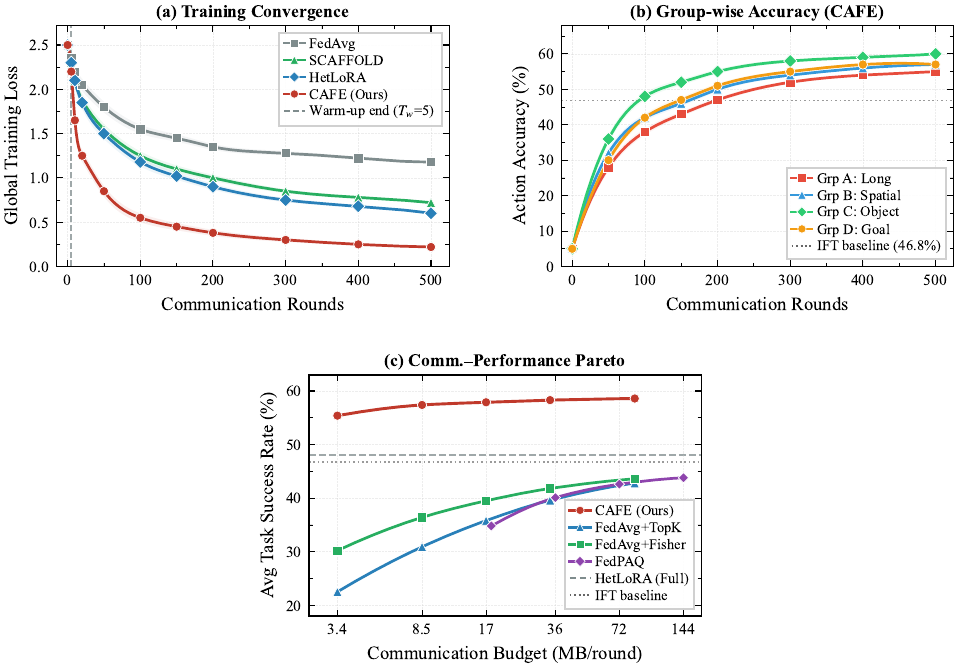}
    \caption{Training convergence under the Mobile Edge regime.}
    \label{fig:convergence}
\end{figure}

Table~\ref{tab:main} presents results under the Mobile Edge channel regime. 
FedAvg (Full) at 144\,MB/round achieves only 44.3\%---below the no-collaboration IFT baseline (46.8\%)---confirming that task heterogeneity induces destructive gradient interference even without compression. 
SCAFFOLD and HetLoRA partially mitigate interference, reaching 48.5\% and 44.6\%, but remain constrained by Euclidean-space aggregation. 
Under the fixed 5\% budget (8.5\,MB/round), magnitude-based FedAvg+TopK collapses to 30.9\%, whereas CAFE (5\%, fixed) achieves 57.4\%, attaining 91.1\% of the centralized joint training (CJT) ceiling and yielding a $+10.6$\,pp collaborative gain over isolated training. 
Furthermore, by enabling channel-adaptive budgeting, CAFE (dyn.\ $K(t)$)
leverages instantaneous uplink capacity to reach 59.2\% success rate with
an average overhead of 17.3\,MB/round (SR/MB\,$=$\,3.42), while the
fixed-budget variant achieves the highest per-bit efficiency at
6.75\,SR-points/MB (8.5\,MB/round), substantially higher than all
baseline methods.

\begin{figure}[t]
    \centering
    \includegraphics[width=0.72\linewidth]{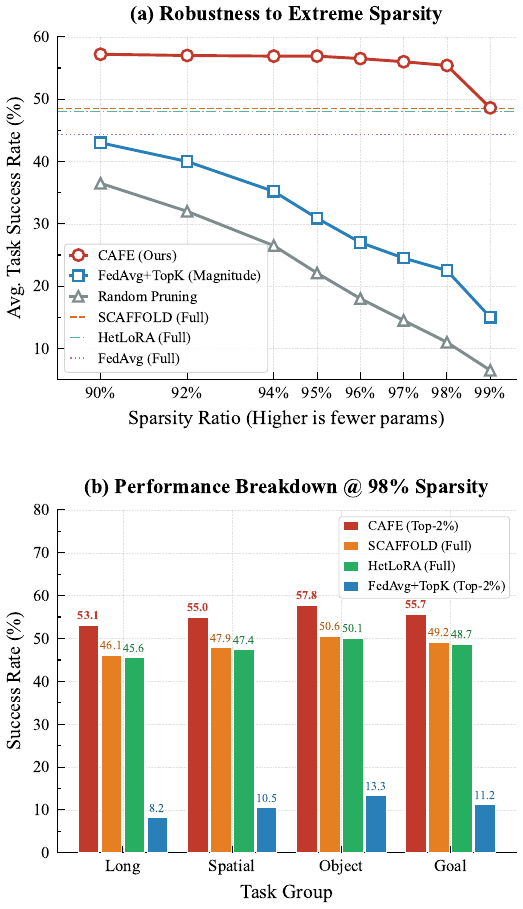}
    \caption{Task success rate vs.\ sparsity ratio.}
    \label{fig:sparsity}
\end{figure}

Fig.~\ref{fig:convergence} illustrates the training convergence and communication-performance Pareto frontier, demonstrating CAFE's consistent superiority. 
Under the dynamic $K(t)$ setting, CAFE reaches the 50\% success rate milestone in 78 rounds, which is 13\% faster than its fixed-budget counterpart (90 rounds), while no baseline achieves this milestone within 500 rounds. 
The Pareto frontier shows CAFE dominating all baselines across 3.4--144\,MB/round, including the WiFi-6 Edge regime (${\approx}$20\,Mbps, ${\approx}$34\,MB/round), despite a narrowing advantage at higher bandwidths.

Fig.~\ref{fig:sparsity} evaluates the robustness of the methods to extreme sparsity by sweeping the sparsity ratio from 90\% to 99\%, spanning budgets from 14.4\,MB to 1.44\,MB. 
As the budget tightens, FedAvg+TopK degrades sharply beyond 90\%, dropping from 30.9\% to 18.2\% at 95\% sparsity. 
In contrast, CAFE maintains a robust success rate of 56.9\% at 95\% sparsity (corresponding to the Cell-Edge regime) and 55.4\% at 98\% sparsity, with performance declining to 48.6\% only under the deep fading extreme of 99\% sparsity. 
This robust 95\%--98\% operating window provides a substantial margin for dynamic $K(t)$ adaptation across all three channel regimes, an advantage unavailable to magnitude-based methods because Fisher scoring successfully preserves high-curvature, low-magnitude parameters.

Table~\ref{tab:ablation} isolates each component's contribution at the
fixed 5\% budget under the Cell-Edge regime, whose near-constant
$\bar{B}_i\approx5$\,Mbps pins $K(t)$ at 8.5\,MB/round and eliminates
channel-induced budget variation---decoupling Fisher scoring (C1) and PSO
compatibility (C2) from the adaptive $K(t)$ mechanism.
Fisher alone contributes $+5.5$\,pp over the magnitude baseline;
PSO alone contributes $+17.2$\,pp, reflecting that aggregation geometry
dominates under task heterogeneity; combining both yields a synergistic
$+26.5$\,pp gain (57.4\%), matching the CAFE (5\%, fixed) entry in
Table~\ref{tab:main} and confirming cross-regime consistency.

\begin{table}[t]
\caption{Ablation Study (5\% Budget, Cell-Edge Regime)}
\label{tab:ablation}
\centering
\small
\setlength{\tabcolsep}{4pt}
\begin{tabular}{l c c c c}
\toprule
\textbf{Variant} & \textbf{Fisher} & \textbf{PSO} & \textbf{MB/Rnd} & \textbf{SR (\%)} \\
\midrule
FedAvg+TopK             & \texttimes & \texttimes & 8.5 & 30.9 \\
FedAvg+Fisher (C1 only) & \checkmark & \texttimes & 8.5 & 36.4 \\
PSO+TopK (no Fisher)    & \texttimes & \checkmark & 8.5 & 48.1 \\
CAFE (Full)             & \checkmark & \checkmark & 8.5 & 57.4 \\
\bottomrule
\end{tabular}
\vspace{1pt}
\par\raggedright\footnotesize
All variants: fixed 5\% budget (8.5\,MB/round).
\end{table}

\section{Conclusion}

We presented CAFE, a curvature-aware sparse uplink framework for federated
foundation-model fine-tuning at the wireless edge. Fisher-information-based
scoring retains high-curvature, output-critical LoRA parameters that magnitude
pruning discards, extending the robust sparsity window from 90\% to 98\%;
a 3GPP-compliant channel-adaptive protocol dynamically derives the per-round
budget $K(t)$ from instantaneous uplink capacity, sustaining deadline
compliance under time-varying fading. Evaluated across three realistic wireless
regimes, CAFE substantially reduces communication overhead while surpassing
full-communication baselines in accuracy, attaining over 91\% of the
centralized performance ceiling. Future work will explore online Fisher estimation to reduce warm-up overhead and
extend CAFE to heterogeneous LoRA rank configurations across clients.
\bibliographystyle{IEEEtran}
\bibliography{references}

\end{document}